\documentclass[oneside]{IEEEtran}
\usepackage[cmex10]{amsmath}
\usepackage{amssymb}
\usepackage{cite}
\usepackage{amsmath}
\usepackage{amssymb}
\usepackage{booktabs}
\usepackage{balance}
\usepackage{subfigure}
\usepackage{multicol}
\usepackage{graphicx}
\usepackage{epsfig}
\usepackage{epstopdf}
\usepackage{algorithm}
\usepackage{algorithmic}
\usepackage{bm}
\usepackage{amsmath, amssymb, amsthm}
\usepackage{array}
\usepackage{makecell} 
\usepackage{multirow}
\usepackage{float}
\usepackage{multicol,multicap,graphicx}
\usepackage{1-in-2}
\usepackage{mathrsfs}
\usepackage{url}
\usepackage{comment}
\usepackage{ifpdf}
\usepackage[bf]{caption2}

\usepackage{color}

\renewcommand\tablename{Table}
\renewcommand\thetable{\arabic{table}}

\renewcommand{\figurename}{Figure}

\begin{document}
%
\title{Toward Low-Altitude Electromagnetic Embodied Intelligence:
An Ultra-Broad-Spectrum World Action Modeling Framework}

\author{Baolin~Chong, Fuhui~Zhou, Qihui~Wu, and Guojun~Cao
}

\maketitle




\section*{\large{Abstract}}

Emerging low-altitude demands are driving networks from connectivity infrastructure toward task-oriented embodied intelligent systems. As heterogeneous electromagnetic capabilities converge on unmanned aerial vehicle (UAV) platforms, the coordinated use of ultra-broad-spectrum (UBS) information provides new opportunities for robust environmental cognition and task-oriented action. However, heterogeneous observations, dynamic observability, and task requirements remain insufficiently connected within a unified predictive process. To address this issue, we propose a UBS world action modeling (WAM) framework for low-altitude electromagnetic embodied intelligence. The framework maintains a persistent cross-spectrum world state from heterogeneous electromagnetic observations, predicts how candidate electromagnetic and spatial actions affect future environments and observations, and generates task-driven multi-UAV actions through a unified prediction-action closed loop. The case study shows that UBS complementarity improves task robustness under individual observation degradation, while UBS-WAM further outperforms current-state-driven and analytical predictive planning methods under combined degradation, demonstrating the value of unifying cross-spectrum world cognition, future prediction, and embodied action formation.

\IEEEpeerreviewmaketitle
\mathfootnote{\centering\footnotesize{\emph{The authors are with Nanjing University of Aeronautics and Astronautics.}
}}

\section*{\large{Introduction}}
Emerging demands such as urban air mobility, low-altitude security, and intelligent airspace management are driving low-altitude networks from connectivity infrastructures toward task-oriented embodied intelligent systems~\cite{yuan2025groundsky,cui2026lawn}. Unmanned aerial vehicles (UAVs) are therefore evolving from mobile communication and sensing terminals into embodied agents that actively acquire electromagnetic information, reposition themselves in physical space, and coordinate their capabilities according to task demands. The key question is no longer only how to provide reliable connectivity, but how to build task-oriented world cognition and translate it into effective actions.

Complex low-altitude tasks require continuous and reliable environmental understanding, while any single spectral band or sensing modality provides only partial evidence. Meanwhile, increasingly diverse electromagnetic capabilities are being integrated onto UAV platforms, making cross-spectrum coordination technically feasible~\cite{jin2025codesign}. In this article, we refer to the task-oriented coordination of heterogeneous electromagnetic capabilities across widely separated spectral regions and sensing mechanisms as ultra-broad-spectrum (UBS) operation. UBS can exploit complementary electromagnetic evidence to support more robust world cognition and action. However, heterogeneous observations differ in measurement mechanisms and information scales, while UAV motion continuously changes observability. The resulting challenge is to connect persistent cross-spectrum world cognition with task-driven electromagnetic and spatial actions.

Existing research has advanced these two aspects largely along separate paths. Cross-spectrum fusion and spectrum intelligence support heterogeneous observation processing and environmental state estimation~\cite{aboulfotouh2025wavesfm,zhou2025spectrumfm}.
Meanwhile, environment-knowledge-assisted approaches such as Radio Maps can support communication-aware trajectory and resource optimization~\cite{zhang2019radiomap,yang2025ckm}. Nevertheless, these approaches are typically designed around specific perception tasks or predefined optimization objectives, leaving task requirements, world prediction, and action formation without a unified predictive model.

To bridge this gap, we introduce world action modeling (WAM)~\cite{zhang2026wamtutorial,ye2026wam} and propose an ultra-broad-spectrum (UBS) WAM framework for low-altitude electromagnetic embodied intelligence, unifying predictive world cognition and task-driven action formation in a closed loop. The world modeling branch organizes heterogeneous electromagnetic observations into a persistent cross-spectrum world state and predicts future states and observations under candidate actions. The action modeling branch transforms tasks into structured requirements, generates candidate UBS actions, and selects actions using world predictions. An urban low-altitude case study further demonstrates the benefits of UBS complementarity and unified world cognition, future prediction, and action formation.

The remainder of this article is organized as follows. Section II presents the overall ultra-broad-spectrum WAM architecture. Sections III and IV elaborate on predictive world modeling and task-driven action modeling, respectively. Section V presents the urban low-altitude case study, Section VI discusses challenges and future directions, and the article concludes thereafter.

\section*{\large{Ultra-Broad-Spectrum World Action Modeling Architecture}}
\label{secII}

\begin{figure}[!t]
    \centering
    \includegraphics[width=0.48\textwidth]{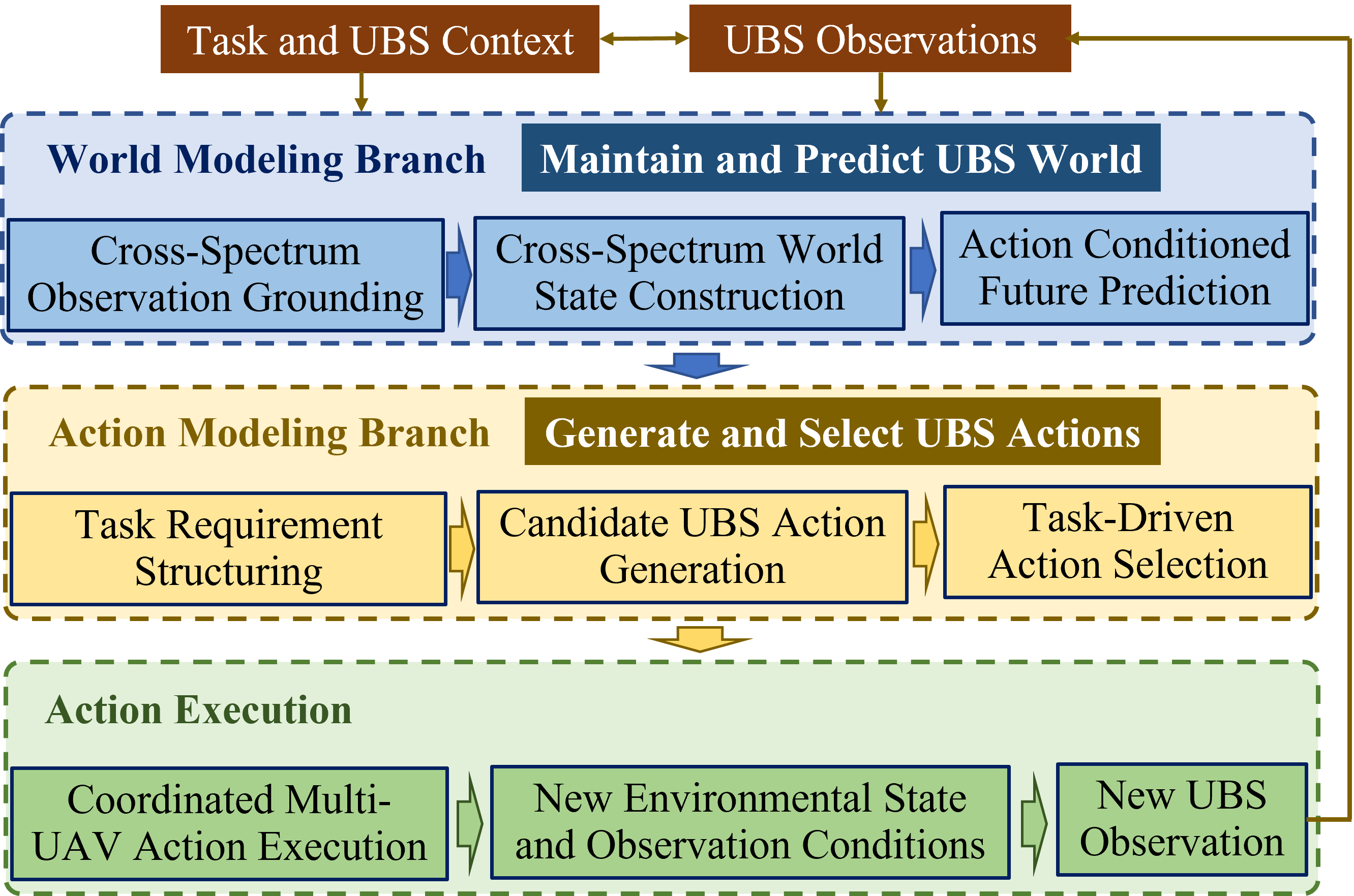}
    \caption{Overall architecture of UBS-WAM for low-altitude electromagnetic embodied intelligence.}
    \label{fig:ubs_wam_architecture}
\end{figure}

This section presents the overall architecture of UBS-WAM. As illustrated in Fig.~\ref{fig:ubs_wam_architecture}, the system starts from task requirements and UBS observations, organizes heterogeneous electromagnetic evidence into a continuously updated cross-spectrum world state, and forms task-oriented actions accordingly. The world model predicts how candidate actions may affect future environmental states and cross-spectrum observability, while the action model generates and selects actions according to the current task. Once executed, electromagnetic and spatial actions reshape both the physical environment and subsequent observation conditions, generating new UBS evidence for the next decision cycle. This interaction forms a predictive closed loop for low-altitude electromagnetic embodied intelligence.

\section*{Task and UBS Context}

The task condition specifies the objectives to be achieved and the associated operational constraints, thereby determining what information is currently required. For example, area patrol primarily emphasizes spatial coverage and anomaly discovery, whereas security monitoring requires evidence that supports target confirmation and continuous tracking. These requirements guide world-state construction, candidate action generation, and action evaluation so that electromagnetic capabilities are organized around the current task.

UBS observations consist of both electromagnetic measurements and their acquisition context. RF, radar, optical, and other observations reveal complementary aspects of the environment, while their interpretation also depends on platform position, motion, and operating state at the time of acquisition. WAM associates these observations with the same physical scene so that heterogeneous electromagnetic evidence can be interpreted consistently and combined according to its relevance to the task.

Together, the task condition and UBS observations define the operating context of WAM. The former specifies what the system needs to understand, while the latter provides the electromagnetic evidence available for building that understanding. As the task and environment evolve, the relevance of different spectral information also changes, allowing UBS capabilities to function as task-oriented cognitive resources rather than a fixed collection of sensing devices.

\section*{Cross-Spectrum World State and Action Space}

The cross-spectrum world state provides a persistent representation of the current environment by associating heterogeneous electromagnetic evidence with common entities, spatial conditions, and cognitive uncertainty. Dynamic entities describe the states and relationships of UAVs, targets, and network nodes, while spatial conditions characterize the communication environment and cross-spectrum observability. Cognitive uncertainty represents missing evidence and unknown environmental conditions. Historical UBS observations are continuously incorporated into this state, enabling the system to maintain a consistent understanding of target motion and changing observation conditions over time.

The action space describes how the embodied system can actively interact with both the electromagnetic and physical environment. UAVs can adjust electromagnetic operating modes, reposition themselves to reshape propagation conditions and observation geometry, and coordinate capabilities across multiple platforms. These electromagnetic and spatial actions jointly determine what information can be acquired in subsequent decision cycles and how effectively that information can support the current task.

The cross-spectrum world state and the action space are therefore inherently coupled. The current world state reveals what remains uncertain and which actions may be valuable, while executed actions alter both the environment and the UBS evidence available afterward. WAM thus represents not only what the system currently knows, but also how it can actively change its observation conditions to improve task-relevant world cognition.

\section*{Predictive Closed-Loop Operation}

At each decision cycle, newly acquired UBS evidence is first incorporated into the cross-spectrum world state to update the estimated environment and its uncertainty. The action modeling branch then combines the current task, world state, and platform capabilities to generate multiple candidate UBS action sequences.

The world model performs finite-horizon rollouts for these candidates and predicts the environmental evolution and future observations associated with each sequence. These predictions describe not only how target and network states may evolve, but also how different electromagnetic modes and spatial configurations affect future cross-spectrum observability. The action model evaluates these predicted outcomes according to the task requirements and selects the action to be executed.

Once the selected action is executed, the environment and observation conditions change accordingly. Newly acquired electromagnetic evidence updates the cross-spectrum world state and triggers the next round of prediction and action formation. UBS-WAM therefore maintains a continuous embodied prediction--action loop: the task determines what information is needed, the world state describes what is currently known, future prediction estimates what different actions may bring, and execution produces new evidence for subsequent cognition and action.

\begin{figure*}[!t]
    \centering
    \includegraphics[width=0.78\textwidth]{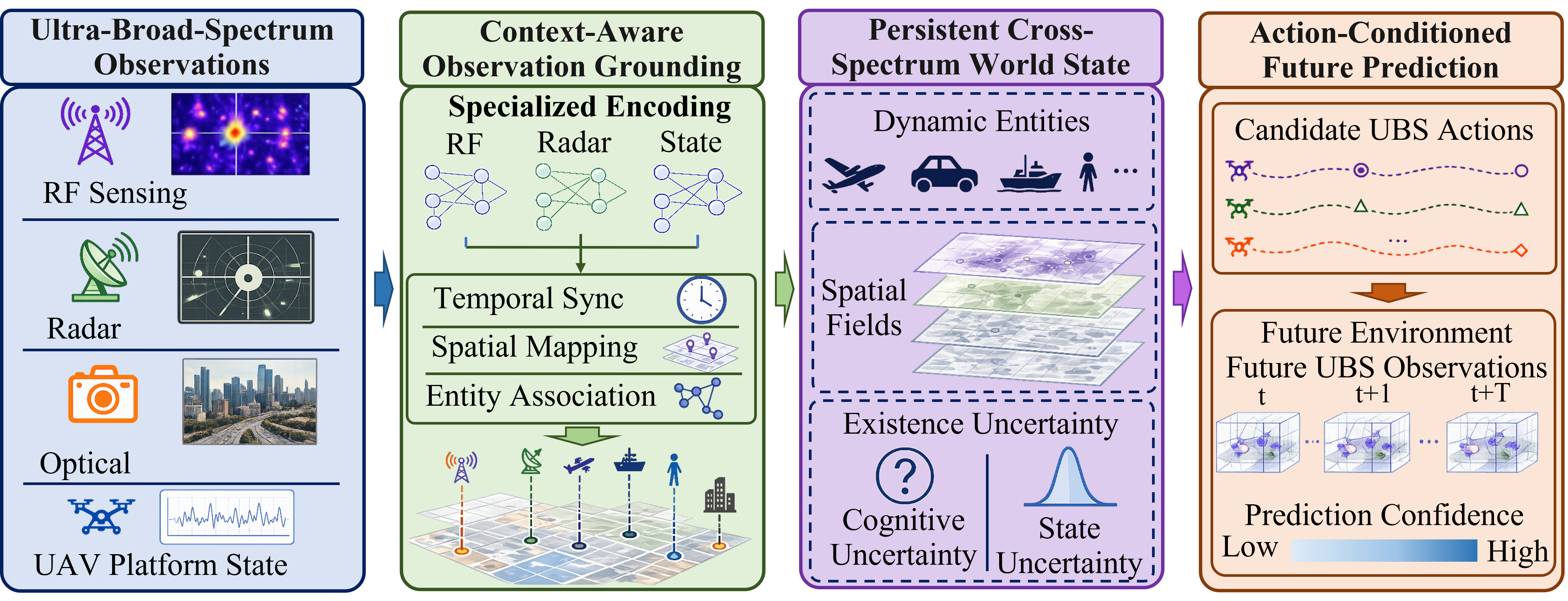}
    \caption{Predictive UBS world modeling.}
    \label{fig:ubs_world_model}
\end{figure*}

\section*{\large{Predictive Ultra-Broad-Spectrum World Modeling}}
\label{secIII}

This section presents the world modeling branch of UBS-WAM, as shown in Fig.~\ref{fig:ubs_world_model}. 
Action-conditioned world models have recently demonstrated the ability to use predicted future states for planning in physical environments~\cite{assran2025vjepa2}.
The branch follows three stages: context-aware observation grounding, persistent cross-spectrum world representation, and action-conditioned future prediction. Heterogeneous electromagnetic observations are first associated with a common physical scene, then accumulated into a continuously updated world state, which is further used to predict how candidate UBS actions may affect future environmental states and cross-spectrum observability.

\section*{Context-Aware Ultra-Broad-Spectrum Observation Grounding}

In complex low-altitude environments, UAV communication and radar
sensing require multiple heterogeneous spectral bands. China has
established corresponding frequency-use provisions for UAV
communications, radar detection, and obstacle avoidance, providing
a spectrum resource basis for multiband communication and sensing
tasks. The diverse electromagnetic capabilities supported by these
resources provide complementary environmental observations for
ultra-broad-spectrum world modeling.

UBS observations arise from different measurement mechanisms and provide information at different scales. The world model first extracts task-relevant representations from each observation while retaining the platform state and electromagnetic context under which it was acquired. RF observations reveal signal activity and propagation variations, millimeter-wave radar provides geometric and motion information, and optical observations contribute semantic and fine-grained spatial evidence. UAV states provide a common spatiotemporal reference for interpreting these heterogeneous observations.

The resulting representations are then grounded into a shared physical scene through temporal synchronization, spatial mapping, and entity association. The objective is not simply to fuse heterogeneous features, but to determine whether observations from different spectral domains correspond to the same object, region, or environmental cause. For example, the same building may simultaneously alter RF propagation, block radar visibility, and cause optical occlusion. Associating such effects with a common scene allows complementary electromagnetic evidence to support a consistent understanding of the environment.

Context-aware grounding therefore provides the interface between heterogeneous UBS observations and the cross-spectrum world state. As new observations arrive, they are continuously associated with existing scene entities and spatial conditions, enabling different electromagnetic capabilities to contribute to the same evolving world representation.

\section*{Persistent Cross-Spectrum World Representation}
The grounded evidence is organized into a persistent cross-spectrum world state composed of dynamic entities, spatial fields, and cognitive uncertainty. Dynamic entities describe UAVs, targets, and network nodes together with their states and relationships. Spatial fields characterize task-relevant environmental conditions, including communication conditions and cross-spectrum observability, while cognitive uncertainty captures missing evidence and unknown or ambiguous states.

Continuously acquired UBS observations are incorporated into the same world state so that environmental cognition persists beyond individual observation instants. When a target temporarily leaves the effective region of a particular modality, its previous motion and associated environmental context are retained. Newly acquired evidence then updates the existing state rather than rebuilding the scene from scratch, allowing the system to maintain continuity under changing electromagnetic observation conditions.

This persistent representation connects UBS observation with embodied action. It describes not only what is currently known about the environment, but also where information remains uncertain or incomplete. These information gaps provide the scene-level basis for generating candidate electromagnetic and spatial actions and for predicting how such actions may improve future observability.

\section*{Action-Conditioned Future Prediction}
Given the current cross-spectrum world state, the world model predicts the future outcomes associated with candidate UBS actions. Each candidate may combine electromagnetic operating modes, spatial movement, and multi-UAV coordination. Conditioned on these actions, the prediction module estimates both the evolution of task-relevant environmental states and the UBS observations that may become available in the future.

Such prediction is essential because embodied actions affect both the world and how the world can subsequently be observed. Changing an electromagnetic operating mode alters the type and quality of available evidence, while UAV movement reshapes propagation conditions and observation geometry. Multi-UAV coordination further changes the spatial complementarity among different electromagnetic capabilities. The world model therefore predicts not only target and network evolution, but also the future effectiveness of different sensing and communication capabilities at candidate locations.

The model also maintains prediction confidence to represent uncertainty caused by interference, observation degradation, and unknown environmental dynamics. After an action is executed, newly acquired UBS observations are incorporated into the world state, and the discrepancy between predicted and observed outcomes is used to refine subsequent rollouts. In this way, the world model continuously connects electromagnetic observation, physical interaction, and future prediction within the embodied UBS-WAM loop.

\section*{\large{Task-Driven Ultra-Broad-Spectrum Multi-UAV Action Modeling}}

\begin{figure}[!t]
    \centering
    \includegraphics[width=0.48\textwidth]{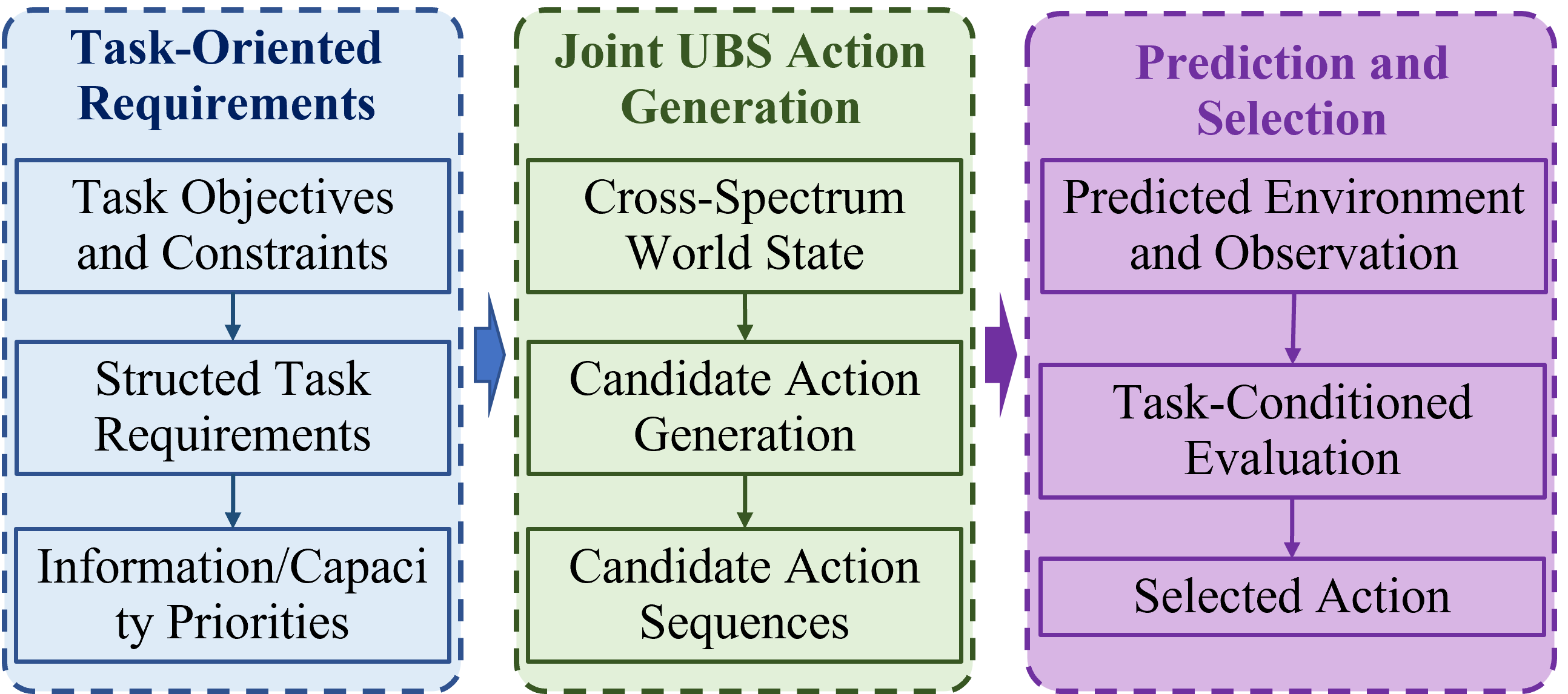}
    \caption{Task-driven multi-UAV action modeling in UBS-WAM.}
    \label{fig:ubs_action_model}
\end{figure}

This section presents the action modeling branch of UBS-WAM, as illustrated in Fig.~\ref{fig:ubs_action_model}. The branch translates task requirements into actionable information and capability demands, generates candidate UBS actions from the current cross-spectrum world state and UAV capabilities, and selects an action according to the future outcomes predicted by the world model. By repeatedly coupling task requirements, world prediction, and electromagnetic and spatial actions, the system can adapt its multi-UAV behavior as both the task and observation conditions evolve.

\section*{Task-Oriented Ultra-Broad-Spectrum Requirements}
Task requirements specify the objectives to be achieved, the associated operational constraints, and the information needed to advance the current task. For example, an urban low-altitude system may initially perform area patrol, but once an unknown target appears, the task shifts toward target discovery, confirmation, and continuous tracking. Such transitions change which environmental evidence is most valuable and which electromagnetic capabilities should receive greater attention.

Task modeling organizes these objectives, constraints, and information needs into structured requirements that can directly guide action generation and evaluation. The requirements determine which elements of the cross-spectrum world state are most relevant to the current task and how different UBS capabilities should be prioritized. During patrol, the system may emphasize coverage and anomaly discovery, whereas security monitoring places greater value on evidence that supports target confirmation and motion estimation.

Structured task requirements therefore provide the interface between task semantics and UBS action formation. They allow the action model to interpret the current world state from a task perspective and provide a common basis for generating and comparing candidate actions.

\section*{Joint Ultra-Broad-Spectrum Action Generation}

The action generation module combines structured task requirements, the current cross-spectrum world state, and UAV capabilities to construct multiple finite-horizon candidate action sequences. Each candidate jointly specifies electromagnetic operating modes, spatial coordination, and multi-UAV role allocation, describing how the system may interact with the environment over the following decision intervals.

These action components are inherently coupled. Electromagnetic operating modes determine what type of evidence can be acquired, UAV positions reshape propagation conditions and observation geometry, and multi-UAV role allocation determines how complementary capabilities are distributed across platforms. Their joint configuration therefore determines not only what the UAVs do, but also what UBS evidence may become available afterward.

Candidate sequences are assembled from reusable action units, such as maintaining or changing an electromagnetic mode, adjusting observation positions, and reorganizing multi-UAV roles. Guided by the task requirements and current world state, the action model combines these units into alternative UBS action sequences that represent different ways of acquiring task-relevant information.

\begin{table*}[t]
\centering
\caption{Task success rate under different electromagnetic degradation conditions (\%). Bold values indicate the best result in each condition.}
\label{tab:task_success}
\vspace{4pt}
\scriptsize
\setlength{\tabcolsep}{4.5pt}
\renewcommand{\arraystretch}{1.12}
\begin{tabular}{cccccccccccc}
\toprule
Method & Clean & \multicolumn{4}{c}{RF Interference INR (dB)} & \multicolumn{2}{c}{Radar Degradation} & \multicolumn{2}{c}{Visual Degradation} & \multicolumn{2}{c}{Combined Degradation} \\
\cmidrule(lr){3-6}\cmidrule(lr){7-8}\cmidrule(lr){9-10}\cmidrule(lr){11-12}
 & & 6 & 12 & 18 & 24 & Mild & Severe & Mild & Severe & Mild & Severe \\
\midrule
RF-Reactive          & 8.00 & 8.00 & 3.00 & 1.00 & 0.00 & 8.00 & 8.00 & 8.00 & 8.00 & 3.00 & 1.00 \\
Radar-Reactive       & \textbf{100.00} & \textbf{100.00} & \textbf{100.00} & 87.00 & 46.00 & 78.00 & 2.00 & \textbf{100.00} & \textbf{100.00} & 78.00 & 0.00 \\
Visual-Reactive      & 89.00 & 89.00 & 89.00 & 74.00 & 37.00 & 89.00 & 89.00 & 7.00 & 0.00 & 7.00 & 0.00 \\
\midrule
UBS-Reactive         & 96.00 & 96.00 & 96.00 & 81.00 & 39.00 & 94.00 & 91.00 & 96.00 & 96.00 & 92.00 & 36.00 \\
UBS-Analytic Planner & 99.00 & 99.00 & 99.00 & 87.00 & 46.00 & \textbf{99.00} & \textbf{97.00} & 99.00 & 97.00 & 99.00 & 55.00 \\
UBS-WAM              & 99.67 & \textbf{100.00} & \textbf{100.00} & \textbf{96.33} & \textbf{54.67} & \textbf{99.00} & \textbf{97.00} & 99.67 & 99.67 & \textbf{99.33} & \textbf{67.67} \\
\bottomrule
\end{tabular}
\end{table*}
  
\begin{table*}[t]
\centering
\caption{Continuous accurate tracking ratio under different electromagnetic degradation conditions (\%). Bold values indicate the best result in each condition.}
\label{tab:tracking_ratio}
\vspace{4pt}
\scriptsize
\setlength{\tabcolsep}{4.5pt}
\renewcommand{\arraystretch}{1.12}
\begin{tabular}{cccccccccccc}
\toprule
Method & Clean & \multicolumn{4}{c}{RF Interference INR (dB)} & \multicolumn{2}{c}{Radar Degradation} & \multicolumn{2}{c}{Visual Degradation} & \multicolumn{2}{c}{Combined Degradation} \\
\cmidrule(lr){3-6}\cmidrule(lr){7-8}\cmidrule(lr){9-10}\cmidrule(lr){11-12}
 & & 6 & 12 & 18 & 24 & Mild & Severe & Mild & Severe & Mild & Severe \\
\midrule
RF-Reactive          & 60.52 & 59.30 & 54.07 & 45.74 & 31.99 & 60.43 & 60.64 & 60.52 & 60.52 & 53.92 & 44.95 \\
Radar-Reactive       & 98.53 & 98.53 & 98.53 & \textbf{98.43} & \textbf{96.87} & 86.78 & 45.63 & 98.53 & 98.53 & 86.50 & 46.16 \\
Visual-Reactive      & 90.84 & 90.84 & 90.84 & 90.43 & 89.03 & 90.73 & 90.68 & 44.13 & 15.86 & 44.31 & 17.01 \\
\midrule
UBS-Reactive         & 93.88 & 93.84 & 93.54 & 92.42 & 91.93 & 92.66 & 91.38 & 93.79 & 93.79 & 90.82 & 75.73 \\
UBS-Analytic Planner & \textbf{98.87} & \textbf{98.87} & 98.87 & 98.42 & 96.75 & 98.22 & 96.39 & \textbf{98.97} & 98.46 & 95.85 & 79.95 \\
UBS-WAM              & 98.81 & \textbf{98.87} & \textbf{98.91} & 98.32 & 94.27 & \textbf{98.49} & \textbf{96.72} & 98.64 & \textbf{98.59} & \textbf{96.04} & \textbf{83.55} \\
\bottomrule
\end{tabular}
\end{table*}

\section*{Predictive Ultra-Broad-Spectrum Action Selection}

The predictive world model introduced in Section~III evaluates each candidate sequence by estimating its future environmental states, UBS observations, and associated prediction confidence. These predictions capture both task-relevant state evolution and how different electromagnetic modes and spatial configurations may change future cross-spectrum observability.

The action model interprets these predicted outcomes according to the current task. Evidence that improves target confirmation or maintains continuous tracking, for example, has direct value in a security-monitoring task, whereas information weakly related to the current objective may receive lower priority. Candidate actions are therefore compared according to their expected task contribution, prediction confidence, and operational feasibility.

The selected action is executed in a receding-horizon manner. After new UBS observations become available, the cross-spectrum world state is updated and the next set of candidate actions is generated and evaluated. In this way, electromagnetic configuration, spatial movement, and multi-UAV coordination are continuously adjusted according to both task demands and predicted future observability, closing the embodied action loop of UBS-WAM.

\begin{figure*}[!t]
    \centering
    \includegraphics[width=0.9\textwidth]{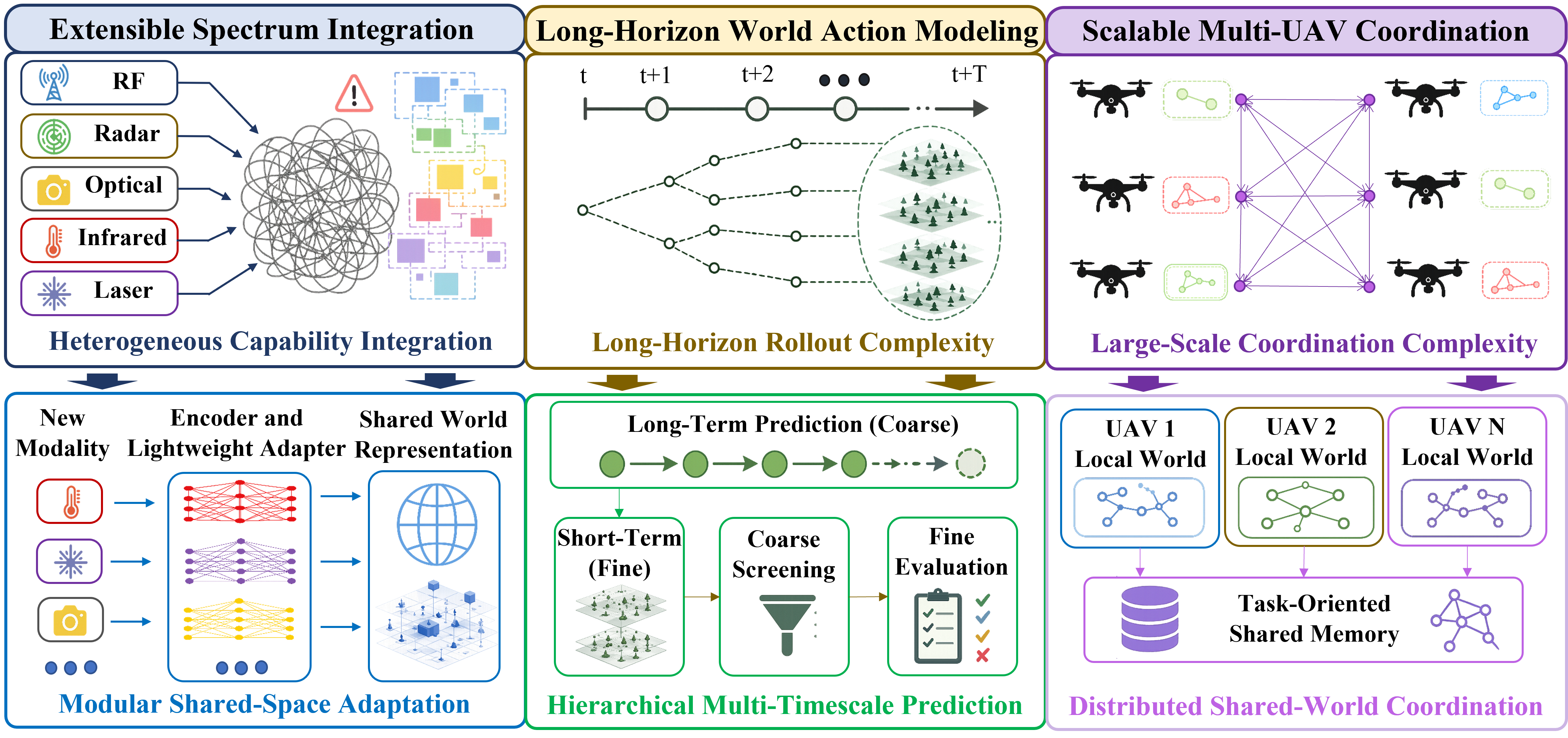}
    \caption{Challenges and future directions for UBS-WAM along three development dimensions: extensible electromagnetic capability integration, long-horizon world action modeling, and scalable multi-UAV coordination.}
    \label{fig:challenges_future}
\end{figure*}

\section*{\large{Case Study}}
\label{sec}

This section evaluates UBS-WAM in an urban low-altitude scenario with task transitions, focusing on the robustness provided by complementary electromagnetic capabilities and the benefit of prediction-driven action formation.

\section*{Scenario and Evaluation Setup}
We construct a $256\,\mathrm{m}\times256\,\mathrm{m}\times60\,\mathrm{m}$ urban low-altitude digital twin containing three cooperative UAVs, randomly distributed ground communication nodes, and one moving unknown UAV. The building layout is derived from real-world OpenStreetMap (OSM) data~\cite{haklay2008osm}, and a Radio Map is generated from the same urban structure to characterize blockage, propagation loss, and communication-service variation within a common spatial reference.
Each episode lasts $60\,\mathrm{s}$, and the action strategy is updated every $2\,\mathrm{s}$. Before the target enters, the UAVs perform area patrol and communication support. After target entry, the task shifts to target discovery, target confirmation, and continuous three-dimensional tracking while maintaining communication services.
The experiment instantiates three representative UBS observation capabilities. Sub-6~GHz RF supports anomaly discovery and preliminary target-confirmation cues, $77\,\mathrm{GHz}$ millimeter-wave radar provides geometric and motion evidence for target confirmation and tracking, and visible-light sensing contributes semantic evidence and fine-grained localization. The modality-specific observation models are calibrated with reference to the RFUAV and MMAUD datasets~\cite{shi2025rfuav,yuan2024mmaud}, while synchronized cross-spectrum observations, environmental evolution, and action feedback are generated within the unified digital twin.

To examine electromagnetic complementarity under degraded conditions, we consider 11 operating conditions: a clean setting, four levels of RF interference, two levels of radar degradation, two levels of visual degradation, and two levels of combined degradation. RF degradation is controlled through interference strength, while radar and visual degradation are modeled by reducing their effective observation probabilities. Combined degradation simultaneously reduces the reliability of multiple observation capabilities. All methods use the same task requirements, sensor calibration, action space, and physical constraints.

The compared methods are as follows:

\begin{itemize}
\item \emph{RF-Reactive, Radar-Reactive, and Visual-Reactive}: use only a single observation modality and form reactive actions based on the current state.
\item \emph{UBS-Reactive}: jointly uses RF, radar, and visual observations and adjusts actions according to the current cross-spectrum state and task requirements, without predicting future action outcomes.
\item \emph{UBS-Analytic Planner}: uses predefined analytical motion and observation models to predict eight candidate action sequences over six decision slots and selects an action according to a fixed task utility.
\item \emph{UBS-WAM}: predicts the future environment and observation outcomes of candidate actions from the cross-spectrum world state and forms an action strategy according to the task requirements.
\end{itemize}

Performance is evaluated using the \emph{task success rate} and \emph{continuous accurate tracking ratio}. A target-present decision slot is counted as accurately tracked when the three-dimensional localization error is no greater than $5\,\mathrm{m}$. The continuous accurate tracking ratio measures the proportion of such slots during target presence. An episode is considered successful when target discovery and confirmation are completed within the prescribed time, the required tracking performance is achieved, and the communication-service requirement is satisfied.

\section*{Results and Discussion}

Tables~\ref{tab:task_success} and~\ref{tab:tracking_ratio} report the task success rate and continuous accurate tracking ratio under different electromagnetic degradation conditions. Single-spectrum reactive methods degrade significantly when their corresponding observations are impaired, whereas UBS-Reactive remains substantially more stable, demonstrating the robustness benefit of cross-spectrum electromagnetic complementarity.

With the same UBS capabilities, UBS-Analytic Planner generally outperforms UBS-Reactive by predicting the future consequences of candidate actions. Under severe combined degradation, the task success rate increases from $36.00\%$ to $55.00\%$, confirming the value of prediction-driven action selection beyond current-state reactive decisions.

UBS-WAM further improves performance by jointly modeling cross-spectrum world cognition, future prediction, and task-driven action formation. Under severe combined degradation, UBS-WAM achieves a task success rate of $67.67\%$ and a continuous accurate tracking ratio of $83.55\%$, compared with $55.00\%$ and $79.95\%$ for UBS-Analytic Planner. These results show that UBS provides robust electromagnetic evidence, while WAM further enables such capabilities to be organized according to their predicted contribution to the overall task.

\section*{\large{Challenges and Future Directions}}

As low-altitude electromagnetic embodied intelligence evolves toward richer capabilities, longer missions, and larger UAV teams, UBS-WAM is expected to expand along three dimensions: capability coverage, temporal horizon, and collaboration scale. As summarized in Fig.~\ref{fig:challenges_future}, these developments introduce new requirements for extensible electromagnetic integration, efficient long-horizon prediction, and scalable multi-UAV coordination.

\section*{Extensible UBS Integration}

Future low-altitude platforms are expected to incorporate increasingly diverse electromagnetic capabilities, including infrared sensing, laser-based sensing, and radio navigation. As the UBS capability space expands, the challenge shifts toward incorporating new capabilities into the existing world representation and action process without repeatedly redesigning the entire framework.

A promising direction is modular shared-space adaptation. Each new capability can retain its specialized representation while a lightweight adapter maps task-relevant information into the existing cross-spectrum world state. Capability descriptors and observation context can further indicate when and where the new source is reliable. Such a plug-and-play mechanism would allow UBS-WAM to extend its electromagnetic capability set while preserving a common world representation and task-driven action interface.

\section*{Long-Horizon World Action Modeling}

As low-altitude missions evolve toward persistent monitoring, long-range operation, and multi-stage execution, UBS-WAM will need to reason over longer temporal horizons. The number of possible world evolutions and candidate action sequences grows rapidly with the prediction horizon, making uniformly fine-grained rollout increasingly costly.

Multi-timescale latent prediction provides a promising direction for extending the effective reasoning horizon while controlling planning complexity~\cite{zhang2026hierarchical}.
Multi-timescale prediction provides a natural solution. Long-term prediction can focus on task stages, major environmental changes, and capability demands, while short-term prediction retains detailed estimates of cross-spectrum observability and UAV states. Candidate actions can first be screened through compact latent rollouts and then evaluated at higher fidelity when necessary. Combined with event-triggered replanning, this coarse-to-fine mechanism can extend the effective reasoning horizon while keeping predictive action formation computationally manageable.

\section*{Scalable Multi-UAV Coordination}

As cooperative UAV teams grow, UBS observations are collected from increasingly diverse locations and the number of possible coordination patterns expands accordingly. Large-scale electromagnetic embodied intelligence therefore requires distributed UAVs to establish task-relevant shared world knowledge without continuously exchanging complete local observation streams.

Recent embodied multi-agent studies further suggest that effective coordination depends on aligning task-relevant world knowledge across partially observable agents~\cite{dongre2026alignment}.
A scalable direction is to combine distributed cross-spectrum world states with task-oriented shared memory. Each UAV can maintain its local world representation and communicate compact updates about task-relevant entities, environmental changes, or important knowledge discrepancies. Shared memory then associates these updates into a common task context, allowing each UAV to retrieve only the information relevant to its current action. Based on this shared world knowledge and local capabilities, UBS-WAM can dynamically reorganize UAV roles and electromagnetic resources, extending task-driven embodied coordination toward larger distributed UAV teams.

\section*{\large{Conclusion}}
This article investigated how heterogeneous electromagnetic capabilities can be organized into task-oriented world cognition and action for low-altitude embodied intelligence. We proposed UBS-WAM, which connects persistent cross-spectrum world representation, action-conditioned future prediction, and task-driven electromagnetic, spatial, and multi-UAV action formation within a predictive closed loop. The urban low-altitude case study demonstrated that UBS complementarity improves task robustness under observation degradation, while UBS-WAM further enhances performance under combined degradation by jointly organizing world cognition, future prediction, and action formation. These results highlight that UBS is not merely a means of expanding information sources; it enables heterogeneous electromagnetic capabilities to become task-oriented cognitive and action resources, providing a unified modeling perspective for low-altitude electromagnetic embodied intelligence.

\bibliographystyle{IEEEtran}
\bibliography{IEEEabrv,ref}	


%
%



\end{document}